\documentclass[letterpaper]{article} 
\usepackage{aaai2027}  
\usepackage[hyphens]{url}  
\usepackage{graphicx} 
\usepackage{natbib}  
\usepackage{caption} 
\usepackage{algorithm}
\usepackage{algorithmic}
\usepackage{multirow}
\usepackage{adjustbox}
\usepackage{makecell}
\usepackage[table]{xcolor}
\definecolor{VerifierCol}{RGB}{246,248,251}
\usepackage{url}            
\usepackage{booktabs}       
\usepackage{amsfonts}       
\usepackage{nicefrac}       
\usepackage{microtype}      
\usepackage{xcolor}         
\usepackage{amssymb}
\usepackage{pifont}
\usepackage{graphicx}
\usepackage{subcaption}
\usepackage{amsmath}

\usepackage{newfloat}
\usepackage{listings}
\DeclareCaptionStyle{ruled}{labelfont=normalfont,labelsep=colon,strut=off} 
\floatstyle{ruled}
\newfloat{listing}{tb}{lst}{}
\floatname{listing}{Listing}

\usepackage{booktabs}

\title{Diffusion Test-Time Scaling via Memory-Induced Sampling \\ and Detail-Sensitive Reward}
\author{
    Yining Huang\textsuperscript{\rm 1}, Jinglin Liang\textsuperscript{\rm 1}, Chao Yin\textsuperscript{\rm 2}, Shuangping Huang\textsuperscript{\rm 1,3}\corresponding
}
\affiliations{
    \textsuperscript{\rm 1}South China University of Technology\\
    \textsuperscript{\rm 2}Zhuzhou CRRC Times Electric Co., Ltd.\\
    \textsuperscript{\rm 3}Pazhou Laboratory\\
    \texttt{eehuangyining@mail.scut.edu.cn, eehsp@scut.edu.cn}

}

\begin{document}

\maketitle

\begin{abstract}
Recently, test-time scaling (TTS) has emerged as a promising paradigm for enhancing pretrained diffusion models at inference time. However, diffusion TTS methods face two key limitations. First, existing methods often rely on standard Gaussian sampling, which uses the same prompt-agnostic proposal for all inputs. Since high-reward noises are sparse and prompt-dependent, such a proposal inefficiently covers promising regions under a limited inference budget. Second, the reward feedback used by existing methods is often dominated by global visual factors, reducing its sensitivity to fine-grained image details. To address these limitations, we propose \textbf{M}emory-\textbf{I}nduced Scaling with \textbf{D}etail-\textbf{S}ensitive Feedback (MIDS), a diffusion TTS framework with two core innovations: Retrieval-Augmented Noise Proposal (RANP) and Detail-Sensitive Reward Evaluation (DSRE). RANP builds a prompt-conditioned Gaussian mixture model (GMM) from retrieved historical noises to improve the efficiency of high-reward noise search, while DSRE emphasizes detail-sensitive regions for more reliable candidate evaluation. Experiments on GenEval and T2I-CompBench with FLUX-1.dev and Stable Diffusion v3 show that MIDS consistently outperforms strong diffusion TTS baselines under matched inference budgets, improving GenEval over vanilla sampling by 17.2\%/22.0\% and over the strongest TTS baseline by 6.0\%/5.5\% on FLUX/SDv3 respectively.
\end{abstract}



\section{Introduction}



Test-time scaling (TTS)~\cite{brown2024large,snell2024scaling,wu2408empirical} improves diffusion-based generation by seeking higher-quality outputs during inference. For text-to-image diffusion models, different initial noises and denoising trajectories can produce substantially different visual results under the same prompt, exposing a rich search space for improving visual quality and prompt alignment~\cite{ma2025inference,guo2024initno}. TTS leverages this search space to enhance pretrained diffusion models without retraining or modifying their parameters.



\begin{figure}[t]
\centering
\vspace{-0.5em}
\includegraphics[width=0.95\columnwidth]{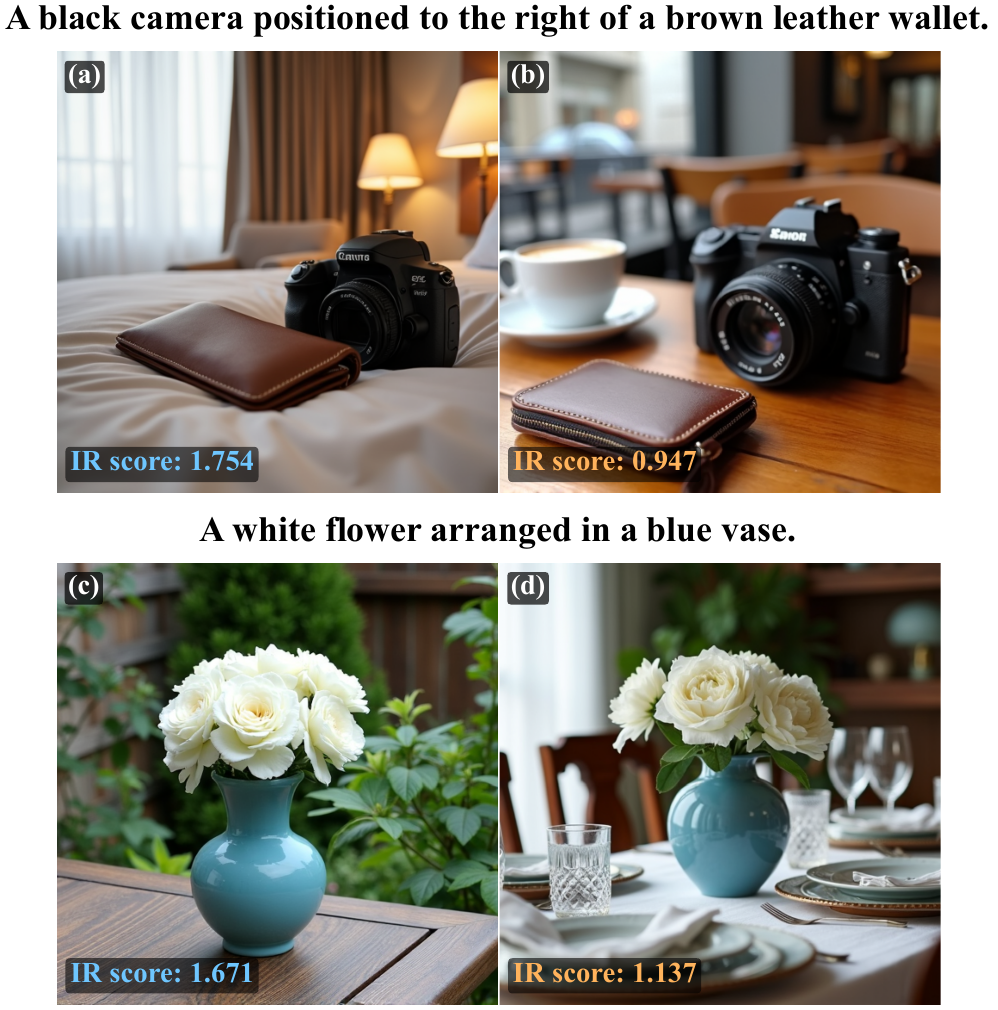}
\vspace{-0.8em}
\caption{
Limited reward sensitivity to prompt-relevant details. 
The right images contain better foreground details but obtain lower IR scores, suggesting that background or style factors can dominate reward scoring and weaken attention to prompt-relevant visual details.
}
\label{fig2:module2_motivation-v2}
\vspace{-1.6em}
\end{figure}

Recent diffusion TTS methods mainly improve generation through either initial-noise search or denoising-trajectory search. Initial-noise methods, such as Best-of-$N$ and Zeroth-order search~\cite{ma2025inference}, sample multiple noises from the standard Gaussian distribution, denoise each candidate into an image, and select the output with the highest terminal reward. Trajectory-level methods~\cite{singhal2025general} instead generate multiple candidate states during denoising, score their predicted clean images, and retain more promising denoising paths. Despite their differences, both paradigms face two common limitations. First, sampling from the standard Gaussian distribution is inefficient for reward-guided TTS. High-reward instances in the noise space are often sparse and prompt-dependent, making them difficult to capture with a prompt-agnostic Gaussian distribution~\cite{zhou2025golden,chen2024find}. This mismatch lowers search efficiency and makes the process more prone to suboptimal initialization under limited inference budgets. Second, current reward models are susceptible to global visual factors involving non-critical image regions. As shown in Fig.~\ref{fig2:module2_motivation-v2}, images with better foreground details may receive lower rewards due to background or style differences that are weakly related to the prompt. Directly using such rewards for TTS may bias candidate ranking toward background or style preferences, while paying insufficient attention to detail-sensitive regions. These observations reveal two further challenges for diffusion TTS: how to approximate a prompt-conditioned distribution of high-reward initial noises, and how to make reward feedback more sensitive to fine-grained generation quality.

\begin{figure}[t]
\centering
\includegraphics[width=1.0\columnwidth]{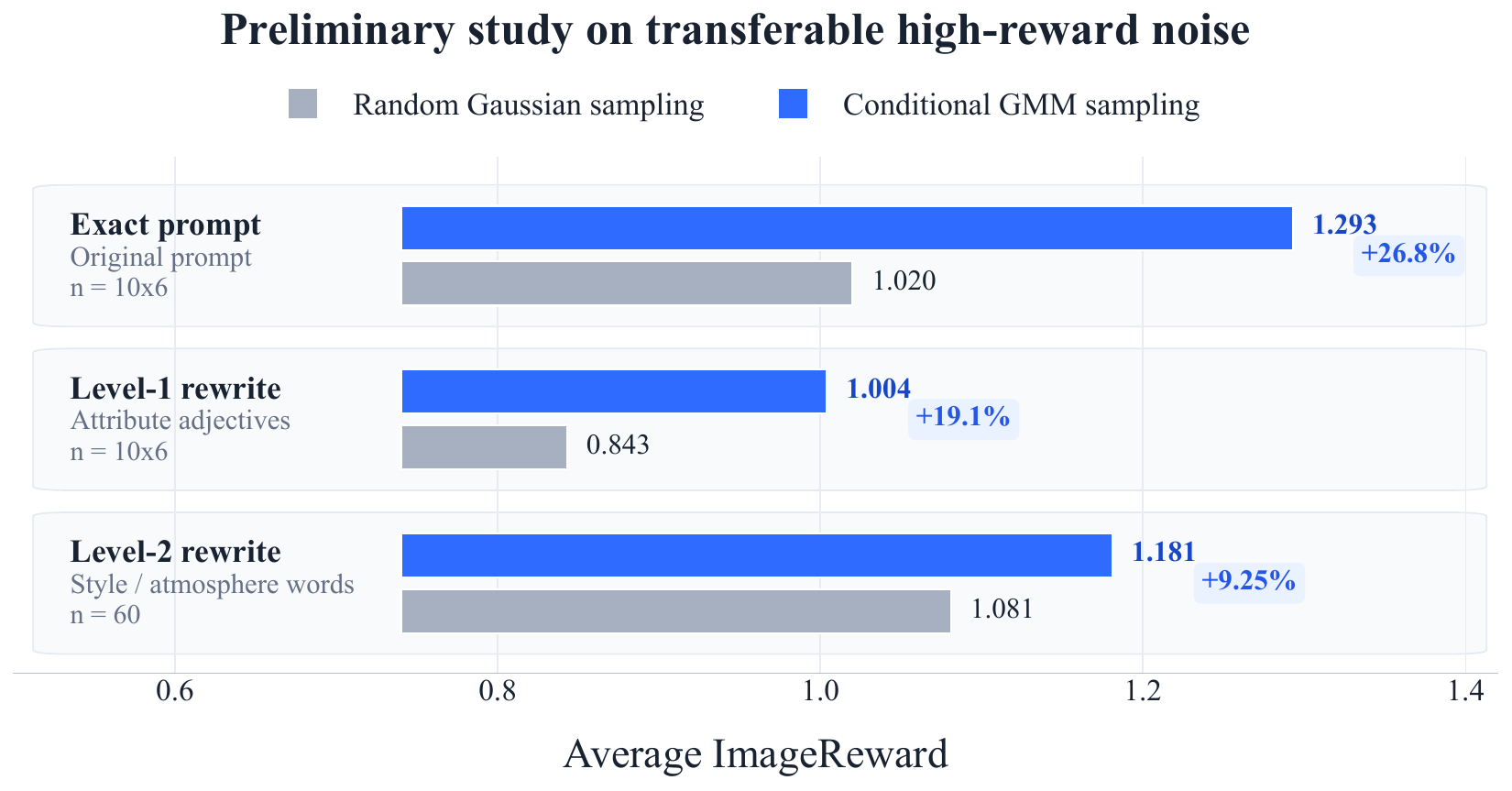} 
\caption{
Preliminary study on transferable high-reward noises.
Conditional GMM sampling constructed from retrieved high-reward noises consistently outperforms random Gaussian sampling on the exact prompt and semantically related rewrites.
}
\label{fig1:preliminary}
\vspace{-0.9em}
\end{figure}

To address these challenges, we propose \textbf{M}emory-\textbf{I}nduced Scaling with \textbf{D}etail-\textbf{S}ensitive Feedback(MIDS), a diffusion TTS framework that couples retrieval-augmented noise proposal with detail-sensitive reward evaluation. The preliminary study in Fig.~\ref{fig1:preliminary} shows that high-reward initial noises can transfer across semantically related prompt rewrites, indicating that successful noises provide transferable initialization cues for related prompts. MIDS therefore maintains a prompt-indexed memory bank, where each historical prompt is associated with its high-reward noises and  scores. Given a query prompt, MIDS retrieves related prompt entries from the memory and uses their high-reward noises to construct a prompt-conditioned Gaussian mixture distribution for initial-noise sampling. After generation and scoring, newly discovered high-reward noises can be written back to the memory bank to inform future noise proposals. Furthermore, to improve reward feedback during denoising, MIDS identifies detail-sensitive regions by computing temporal residuals and spatial finite-difference gradients on intermediate clean latent predictions. Based on these regions, MIDS designs a fine-grained reward function that places greater emphasis on image details while accounting for full-image quality. Overall, MIDS improves the generation performance of diffusion models by jointly refining both where to sample and how to evaluate across diverse prompts.





Extensive experiments show that MIDS consistently outperforms strong diffusion TTS baselines under matched inference budgets. On GenEval, MIDS improves the score over the base model by 17.2\% on FLUX and 22.0\% on SDv3, and further surpasses the representative trajectory-level TTS baseline Feynman-Kac (FK) by 6.0\% and 5.5\%, respectively. It also achieves the best results across all T2I-CompBench categories on both backbones, demonstrating improved compositional fidelity. Scaling analysis further shows that MIDS can match FK with about 25\% of the inference budget, indicating stronger generation quality and higher search efficiency.

Our main contributions are summarized as follows:

\begin{itemize}



\item We introduce \textbf{Memory-Induced Scaling with Detail-Sensitive Feedback (MIDS)}, a diffusion test-time scaling framework that jointly improves inference-time search through conditioned noise sampling and fine-grained reward feedback. 


\item We develop \textbf{Retrieval-Augmented Noise Proposal (RANP)},
which retrieves high-reward initial noises from related prompts and
uses them to construct a prompt-conditioned GMM that guides sampling
around promising initializations.

\item We develop \textbf{Detail-Sensitive Reward Evaluation (DSRE)}, which adjusts reward sensitivity across different visual regions and establishes a more reliable evaluation criterion for selecting candidates with better fine-grained generation quality.

\item Comprehensive experiments across multiple benchmarks and diffusion backbones show improvements over the evaluated diffusion TTS baselines.

\end{itemize}

\section{Related Work}

\subsubsection{Text-to-Image Generation.}
Text-to-image generation has evolved from early conditional generative models to large-scale diffusion systems. Early works such as \cite{reed2016generative,xu2018attngan} demonstrated the feasibility of synthesizing images from natural language descriptions and highlighted the importance of fine-grained text-image alignment \cite{guo2026plan,peng2026dual,zhang2025mpdrive,dai2023disentangling}. Large-scale autoregressive models such as \cite{ramesh2021zero} further advanced open-domain generation through language-vision modeling. More recently, diffusion models, represented by \cite{nichol2021glide,rombach2022high,esser2024scaling}, have become the dominant paradigm due to their strong fidelity, semantic alignment, and flexible conditioning~\cite{dai2024one,dai2025beyond,liang2024diffusion}. Built on this diffusion-based generation paradigm, our work studies how to improve text-to-image generation through training-free inference-time optimization.

\subsubsection{Test-Time Scaling.}
Existing diffusion TTS methods mainly organize inference-time search at two stages of the sampling process. One line of work searches over initial noises. Best-of-$N$ sampling draws a pool of Gaussian initial noises, denoises each one into a final image, and returns the result with the highest reward score. Zeroth-order search further treats the initial noise as an optimization variable and updates it through multiple rounds of reward-guided search~\cite{ma2025inference}. These methods are simple and model-agnostic, but their prompt-agnostic Gaussian proposal can become inefficient when high-reward regions are sparse under a fixed inference budget.

Another line of work applies reward feedback along the denoising process. Methods such as~\cite{singhal2025general} create multiple candidate states at intermediate denoising steps, estimate the corresponding predicted clean images \(\hat{x}_0\), and retain branches with higher reward estimates for subsequent denoising. However, conventional prompt-image rewards tend to emphasize coarse semantics, background style, and overall plausibility, leaving detail-sensitive regions weakly reflected in branch ranking. Recent work such as~\cite{ren2025scale} explores selective computation over defect-prone local regions, providing a useful direction for more focused test-time scaling. Nevertheless, perturbing only local regions mainly supports regional correction and may limit the exploration of overall image alternatives. In contrast, our work improves both the prompt-conditioned noise proposal and the detail-sensitive reward feedback used in trajectory-level test-time optimization.

\section{Preliminaries and Problem Statement}
\label{headings}
We consider test-time scaling for a fixed text-to-image diffusion model. Given a prompt \(q\), the sampler starts from an initial noise \(z_T\sim\mathcal{N}(0,I)\) and iteratively denoises it into a final image \(x=G_\theta(z_T,q)\), where \(\theta\) remains fixed during inference. At an intermediate timestep \(t\), the denoiser provides a clean latent prediction \(\hat{z}_0\) from the current noisy state \(z_t\). Depending on the sampler parameterization, this prediction can be obtained directly from the model output or computed through the corresponding Tweedie’s formula. This prediction is used later to evaluate denoising branches and identify unstable regions during sampling.

Given a reward model \(R(\cdot,q)\), diffusion TTS aims to obtain a high-quality image under a limited inference-time budget. A standard initial-noise scaling strategy samples multiple noises from the Gaussian prior and selects the highest-reward output:
\begin{gather}
z_T^{(i)} \sim \mathcal{N}(0,I),\quad
x^{(i)} = G_\theta\bigl(z_T^{(i)},q\bigr),\quad
i=1,\ldots,N,
\label{eq:sampling}\\
x^\star = \arg\max_i R\bigl(x^{(i)},q\bigr).
\label{eq:best-sample}
\end{gather}
However, repeated Gaussian sampling can be inefficient when high-reward noises are sparse and prompt-dependent.

We therefore consider a targeted TTS formulation that samples from a prompt-conditioned proposal distribution \(p_{\mathrm{prop}}\) and ranks candidates with a detail-sensitive scoring function \(\widetilde{R}\):
\begin{align}
z_T^{(i)} \sim p_{\mathrm{prop}}(z_T\mid q), \quad
x^\star=\arg\max_i \widetilde{R}(x^{(i)},q).
\end{align}
This formulation enables a dynamic diffusion TTS strategy that can adjust inference-time search according to each input prompt.



\section{Methodology}

\begin{figure*}[t]
\centering
\includegraphics[width=1.0\textwidth]{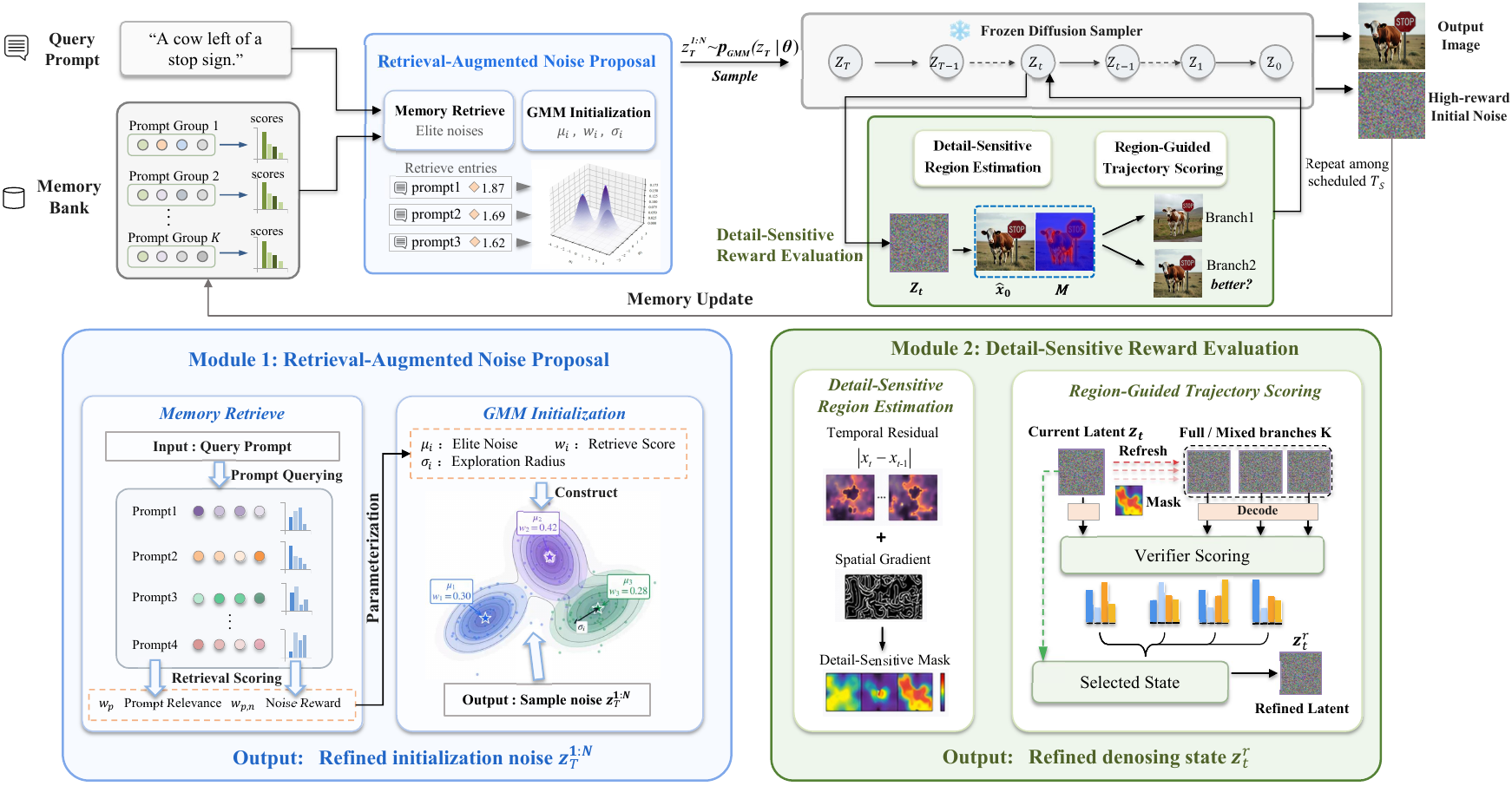}
\vspace{-1.5em}
\caption{
Overview of the proposed MIDS framework. Given a query prompt, Retrieval-Augmented Noise Proposal (RANP) retrieves prompt-relevant high-reward noises from the memory bank and constructs a prompt-conditioned GMM prior for initial-noise sampling. The sampled noises are then passed to the frozen diffusion sampler. During denoising, Detail-Sensitive Reward Evaluation (DSRE) estimates detail-sensitive regions from intermediate denoising states and uses them to guide branch scoring and state selection at scheduled timesteps. The upper panel shows the overall inference pipeline, while the lower panels provide detailed illustrations of RANP and DSRE.
}
\label{fig2:main}
\vspace{-0.9em}
\end{figure*}

As illustrated in Fig.~\ref{fig2:main}, we propose \textbf{M}emory-\textbf{I}nduced Scaling with \textbf{D}etail-\textbf{S}ensitive Feedback (MIDS), a diffusion TTS framework composed of two modules. The first module, Retrieval-Augmented Noise Proposal (RANP), maintains a memory bank of historical high-reward noises and uses it to construct a more informative initialization distribution. The second module, Detail-Sensitive Reward Evaluation (DSRE), introduces detail-aware reward feedback to guide trajectory-level scaling during denoising. Together, these two modules improve diffusion TTS from both initial-noise sampling and trajectory reward evaluation, enabling more adaptive and computation-efficient inference-time optimization.


\subsection{Retrieval-Augmented Noise Proposal}

The distribution of high-reward initial noises deviates from the standard Gaussian prior and is often sparse and prompt-dependent. Therefore, efficient diffusion TTS requires an initialization prior that better matches these promising regions. In the following, we first formulate the high-reward noise distribution as a prompt-conditioned GMM and describe its construction, and then introduce how RANP samples from this prior and updates the memory after scaling.

\begin{algorithm}[t]
\caption{Retrieval-Augmented Noise Proposal}
\label{alg:gmm_init}
\small
\begin{algorithmic}[1]
\REQUIRE Prompt $q$, memory bank $\mathcal{M}$, sample budget $N$
\ENSURE Initial noises $\mathcal{Z}_q=\{z_T^{(n)}\}_{n=1}^{N}$

\STATE Retrieve elite noises 
\(\mathcal{E}_q=\{(z_i,s_i,r_i)\}_{i=1}^{M}\) from \(\mathcal{M}\).

\STATE Compute confidence \(a_i=s_i\,\mathrm{Norm}(r_i)\), and normalize it to \(\bar{a}_i\in[0,1]\).

\STATE Set mixture weight and exploration radius:
\[
w_i=\frac{a_i}{\sum_{j=1}^{M}a_j},\quad
\sigma_i=\sigma_{\min}+(\sigma_{\max}-\sigma_{\min})(1-\bar{a}_i).
\]

\STATE Construct the prompt-conditioned GMM:
\[
p_{\mathrm{GMM}}(z_T\mid q)=
\sum_{i=1}^{M}w_i\mathcal{N}(z_T;z_i,\sigma_i^2 I).
\]

\STATE Sample $\mathcal{Z}_q=\{z_T^{(n)}\sim p_{\mathrm{GMM}}(z_T\mid q)\}_{n=1}^{N}$.
\RETURN $\mathcal{Z}_q$
\end{algorithmic}
\end{algorithm}

\subsubsection{Prior Representation and GMM Modeling.}
The key motivation of RANP is that high-reward noises are not isolated to a single prompt. As shown in Fig.~\ref{fig1:preliminary}, high-score noises can transfer across semantically related prompt rewrites, suggesting that related prompts provide useful empirical support for modeling the initialization prior of a new query. Therefore, instead of sampling only from the standard Gaussian prior\cite{peng2025globally,peng2025proxy,dai2025vg,zhong2026lleot}, RANP retrieves high-reward noises from semantically related prompts and uses them to construct a prompt-conditioned proposal distribution.

A GMM is suitable for this purpose because it converts discrete retrieved noises into a continuous and multi-component sampling distribution. Each component represents a local neighborhood around one retrieved high-reward initial noise, while the mixture form preserves multiple plausible generation modes such as different layouts, viewpoints, or object arrangements. Each memory entry stores a prompt \(q_j\) and its noise--reward pairs.
For a query \(q\), let
\(\mathcal{E}_q=\{(z_k,s_k,r_k)\}_{k=1}^{M}\) denote the retrieved
candidates, where \(z_k\) is a stored noise, \(s_k\) is its source
prompt's relevance to \(q\), and \(r_k\) is its stored reward. We define the component confidence as \(a_k=s_k\phi(r_k)\), where \(\phi(\cdot)\) normalizes reward scores within the retrieved set. The mixture weight and exploration radius are then computed as
\begin{equation}
w_k=\frac{a_k}{\sum_{j=1}^{M}a_j},\;
\sigma_k=\sigma_{\min}+(\sigma_{\max}-\sigma_{\min})(1-\bar{a}_k).
\end{equation}
where \(\bar{a}_k\) is the min-max normalized confidence. Thus, more relevant and higher-reward noises receive larger mixture weights and smaller exploration radii, while less certain components retain broader exploration. The resulting proposal prior is
\begin{equation}
p_{\mathrm{GMM}}(z_T\mid q)=
\sum_{k=1}^{M}w_k\mathcal{N}(z_T;z_k,\sigma_k^2I).
\label{eq:gmm_noise_proposal}
\end{equation}

\subsubsection{Noise Sampling and Memory Update.}
Given the prompt-conditioned GMM prior in Eq.~\ref{eq:gmm_noise_proposal}, RANP samples a set of initial noises
\begin{align}
\mathcal{Z}_q=\{z_T^{(n)}\sim p_{\mathrm{GMM}}(z_T\mid q)\}_{n=1}^{N}.
\end{align}
These samples are then passed to the frozen diffusion sampler for candidate generation. Since the proposal distribution is centered around retrieved high-reward noises while retaining component-level exploration, it biases sampling toward promising regions without directly reusing historical noises.

After candidate generation and reward selection, RANP updates the memory with newly discovered high-reward noises. Let \(z_T^\star\) denote an accepted high-reward noise with reward score \(R^\star\). We first find the most similar memory prompt,
\begin{align}
j^\star=\arg\max_j \mathrm{sim}(q,q_j).
\end{align}

If \(\mathrm{sim}(q,q_{j^\star})>\tau_m\), where \(q_j\) is an existing memory prompt and \(\tau_m\) is the memory matching threshold, we update the
noise--reward pool \(\mathcal{M}_{j^\star}\) of the matched prompt:
\begin{equation}
\mathcal{M}_{j^\star}\leftarrow
\operatorname{Top}_{L}\!\left(
\mathcal{M}_{j^\star}\cup\{(z_T^\star,R^\star)\}\right).
\label{eq:memory_update}
\end{equation}
Here \(\operatorname{Top}_{L}\) keeps the \(L\) highest-reward pairs.
Otherwise, we create a new entry for \(q\) with the new pair. The update enriches a related entry or creates a new one,
building a prompt-indexed pool of high-reward noises for future retrieval.

\begin{table*}[!ht]
\centering
\vspace{0.2em}
\scriptsize
\setlength{\tabcolsep}{3.0pt}
\renewcommand{\arraystretch}{0.8}

\resizebox{0.94\textwidth}{!}{%
\begin{tabular}{ccccccccccccc}
\toprule
\multirow{2}{*}{\raisebox{-0.35ex}{Backbone}} &
\multirow{2}{*}{\raisebox{-0.35ex}{Method}} &
\multirow{2}{*}{\raisebox{-0.35ex}{Online NFEs}}
& \multicolumn{4}{c}{GenEval}
& \multicolumn{6}{c}{T2I-CompBench} \\
\cmidrule(lr){4-7} \cmidrule(lr){8-13}
& &
& \cellcolor{gray!12}IR$\uparrow$ & GE$\uparrow$ & HPS$\uparrow$ & CLIP$\uparrow$
& Color$\uparrow$ & Shape$\uparrow$ & Texture$\uparrow$ & Spatial$\uparrow$ & Non-Sp.$\uparrow$ & Complex$\uparrow$ \\
\midrule

\multirow{5}{*}{Flux}
& Vanilla & 50
& \cellcolor{gray!12}0.9159 & 0.6516 & 0.293 & 0.273
& 0.7692 & 0.5187 & 0.6287 & 0.2429 & 0.2694 & 0.3600 \\
& BoN & 800
& \cellcolor{gray!12}1.3153 & 0.7063 & 0.298 & 0.285
& 0.8203 & 0.6274 & 0.7364 & 0.3151 & 0.2856 & 0.3810 \\
& ZO & 800
& \cellcolor{gray!12}1.3198 & 0.7104 & 0.304 & 0.279
& 0.8311 & 0.6296 & 0.7441 & 0.3189 & 0.2934 & 0.3897 \\
& FK & 800
& \cellcolor{gray!12}\underline{1.3679} & \underline{0.7206} & \underline{0.311} & \underline{0.288}
& \underline{0.8474} & \underline{0.6343} & \underline{0.7486} & \underline{0.3224} & \underline{0.3017} & \underline{0.3989} \\
& \textbf{Ours} & 800
& \cellcolor{gray!12}\textbf{1.4925} & \textbf{0.7638} & \textbf{0.344} & \textbf{0.312}
& \textbf{0.8617} & \textbf{0.6449} & \textbf{0.7641} & \textbf{0.3459} & \textbf{0.3215} & \textbf{0.4112} \\
\midrule

\multirow{5}{*}{SDv3}
& Vanilla & 28
& \cellcolor{gray!12}0.8814 & 0.6165 & 0.269 & 0.263
& 0.8454 & 0.7146 & 0.8279 & 0.2881 & 0.2811 & 0.3947 \\
& BoN & 448
& \cellcolor{gray!12}1.3176 & 0.7054 & 0.277 & 0.286
& 0.8897 & 0.7381 & 0.8437 & 0.3431 & 0.3016 & 0.4173 \\
& ZO & 448
& \cellcolor{gray!12}\underline{1.3842} & 0.7016 & 0.279 & 0.289
& 0.8913 & 0.7494 & \underline{0.8554} & 0.3514 & 0.3083 & 0.4198 \\
& FK & 448
& \cellcolor{gray!12}1.3465 & \underline{0.7126} & \underline{0.295} & \underline{0.290}
& \underline{0.9067} & \underline{0.7517} & 0.8493 & \underline{0.3728} & \underline{0.3179} & \underline{0.4216} \\
& \textbf{Ours} & 448
& \cellcolor{gray!12}\textbf{1.4776} & \textbf{0.7519} & \textbf{0.317} & \textbf{0.304}
& \textbf{0.9261} & \textbf{0.7761} & \textbf{0.8745} & \textbf{0.3795} & \textbf{0.3394} & \textbf{0.4542} \\
\bottomrule
\end{tabular}%
}
\caption{Main results on compositional text-to-image generation across different backbones and benchmarks. Higher is better for all metrics except NFEs. Best results are in bold and second-best results are underlined. The shaded IR column is verifier-aligned, while official GenEval and T2I-CompBench scores serve as the primary compositional metrics.}
\label{tab:main_results_merged}

\end{table*}

\subsection{Detail-Sensitive Trajectory Evaluation}

Fine-grained regions can strongly affect the final perceptual quality of generated images, but their errors may be weakly reflected by whole-image rewards. DSRE addresses this by making trajectory evaluation more sensitive to detail-relevant regions. In the following, we first introduce how to estimate these regions from denoising states without external supervision, and then describe how to use them to construct a scoring function that better reflects fine-grained improvements.

\subsubsection{Detail-Sensitive Region Estimation.}
Regions with large temporal variation or strong spatial gradients
during denoising can contain rich local details and help guide
candidate scoring. This section describes how DSRE estimates these regions from intermediate denoising states.

DSRE is applied in the early-to-middle denoising stage, e.g., \(t\in[0.15,0.5]\) under normalized denoising progress. In this interval, the global layout has largely emerged while local structures remain adjustable~\cite{fu2024generate,si2024freeu,meng2021sdedit}. This avoids unreliable clean predictions at very early steps and excessive perturbation of already stabilized details at late steps. Additional analysis of different reward-guidance schedules is provided in the supplementary material.

Region estimation is performed on the predicted clean latent sample \(\hat{z}_0^t\), arranged as a two-dimensional latent grid aligned with the generated image layout. The temporal residual,
\begin{align}
D_t^{\mathrm{temp}}=|\hat{z}_0^{\,t}-\hat{z}_0^{\,t+\Delta t}|,
\end{align}
highlights regions whose predicted content remains unstable across adjacent denoising steps. The spatial gradient response \(D_t^{\mathrm{spat}}\) is computed by finite differences along horizontal and vertical directions on the same latent grid, emphasizing regions with dense structural variation. We average each response over the latent channels to obtain a
scalar response at each spatial location. The resulting maps
\(\bar{D}_t^{\mathrm{temp}}\) and \(\bar{D}_t^{\mathrm{spat}}\)
are fused as
\begin{align}
D_t =
\bar{D}_t^{\mathrm{temp}}
+
\lambda_e \bar{D}_t^{\mathrm{spat}},
\label{eq:detail_sensitive_map}
\end{align}
where \(\lambda_e\) controls the contribution of structural variation. We select high-response locations in \(D_t\) and smooth them with local averaging to obtain a soft mask \(M_t\), which is used for subsequent candidate scoring.

\subsubsection{Region-Guided Trajectory Scoring.}
A trajectory-level scaling step should construct valid branches at the current denoising state and score whether these branches improve generation quality. Given the detail-sensitive mask \(M_t\), DSRE first reconstructs same-timestep candidate states and then evaluates them through full-state and region-mixed predictions.


Directly perturbing the current state \(z_t\) may introduce a
residual noise magnitude that is inconsistent with timestep \(t\).
To obtain a same-timestep branch, MIDS extracts and refreshes the
residual using the rectified-flow parameterization:
\begin{equation}
\begin{aligned}
\epsilon_t^{\mathrm{base}}
  &= \frac{z_t-(1-\sigma_t)\hat{z}_0^t}{\sigma_t},\\
\tilde{z}_t
  &= (1-\sigma_t)\hat{z}_0^t+\sigma_t\tilde{\epsilon}_t .
\end{aligned}
\label{eq:branch_state_refresh}
\end{equation}
Here \(\sigma_t>0\) is the noise scale at the current timestep,
and \(\tilde{\epsilon}_t\) is the refreshed residual obtained
from \(\epsilon_t^{\mathrm{base}}\).

MIDS evaluates the reconstructed branch from two complementary views. The full reconstructed state \(\tilde{z}_t\) tests whether the refreshed residual leads to a better overall denoising direction. The mixed state blends the refreshed and base states according
to the soft mask \(M_t\):
\begin{equation}
z_t^{\mathrm{mix}}
=
(1-M_t)\odot z_t
+
M_t\odot\tilde{z}_t .
\label{eq:mixed_branch_state}
\end{equation}
The full branch preserves trajectory-level exploration, while the mixed branch checks whether detail-sensitive changes remain compatible with the rest of the image. Let \(\hat{x}_{0,\mathrm{full}}^t\) and \(\hat{x}_{0,\mathrm{mix}}^t\) denote the decoded clean predictions induced by \(\tilde{z}_t\) and \(z_t^{\mathrm{mix}}\), respectively. MIDS combines their rewards as
\begin{equation}
S_t
=
(1-\lambda_s)R(\hat{x}_{0,\mathrm{full}}^t,q)
+
\lambda_s R(\hat{x}_{0,\mathrm{mix}}^t,q),
\label{eq:branch_score}
\end{equation}
where \(\lambda_s\) controls the contribution of region-preserving evaluation. MIDS compares \(S_t\) with the base trajectory score and retains the better states's full branch for subsequent denoising, encouraging fine-grained improvements while preserving full-image quality.

\begin{figure*}[t]
\centering
\includegraphics[width=0.9\textwidth]{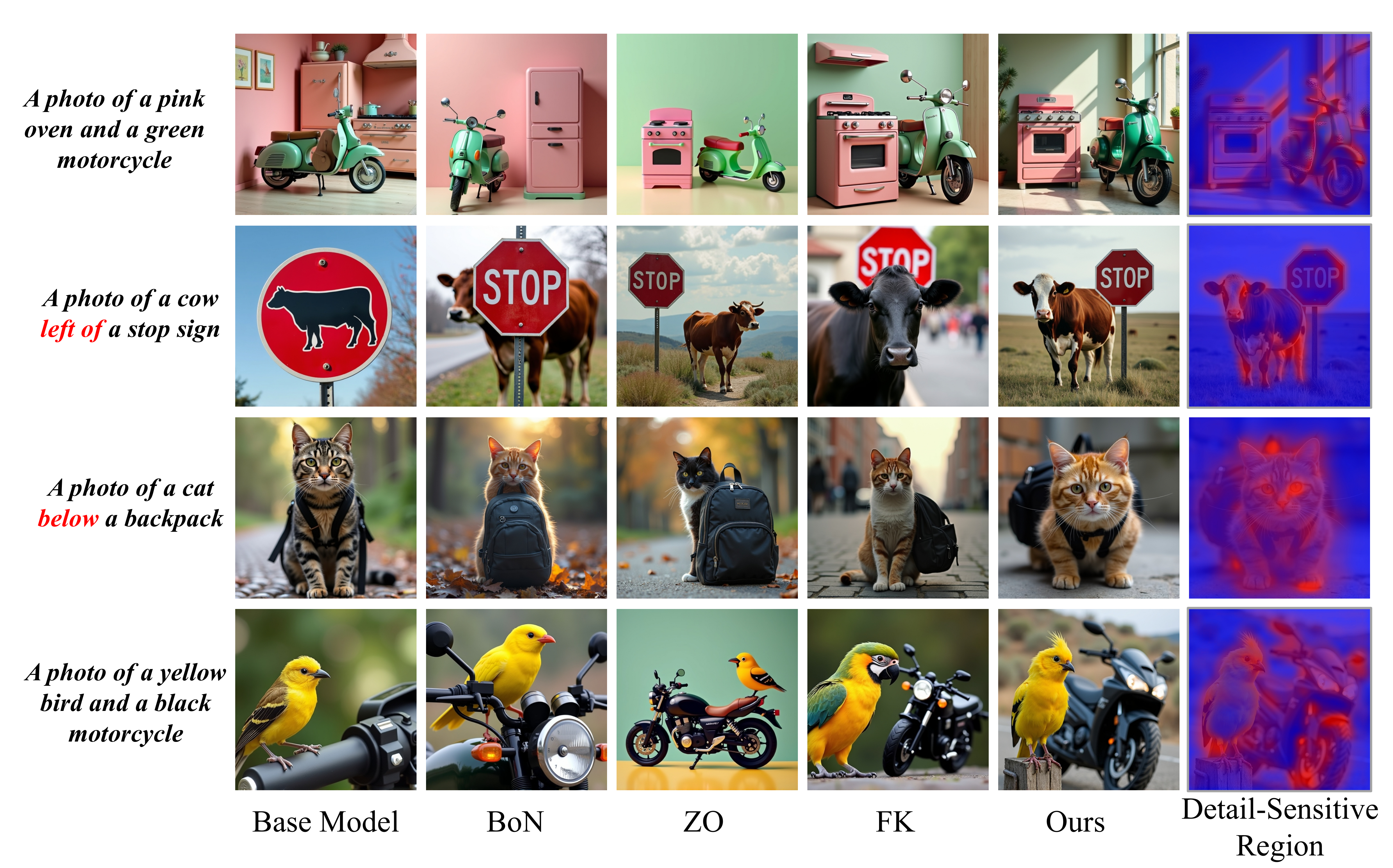}
\caption{Qualitative results on GenEval with FLUX. Each row shows one compositional prompt, with columns corresponding to the base model, BoN, ZO, FK, MIDS, and the detail-sensitive regions identified by MIDS during generation. }
\label{fig3:main}
\end{figure*}

\section{Experiment}

\subsubsection{Benchmarks and Metrics.}
We evaluate MIDS on two compositional text-to-image benchmarks: GenEval~\cite{ghosh2023geneval,singhal2025general,esser2024scaling,xie2024show,dai2026guided} and T2I-CompBench~\cite{huang2023t2i,ma2025inference,zhang2025compass}. GenEval contains prompts for object existence, counting, attributes, and spatial relations, while T2I-CompBench covers broader compositional cases including color, shape, texture, spatial, non-spatial, and complex relations. We report the official GenEval overall score and the official T2I-CompBench subtask scores as primary compositional metrics. We additionally report ImageReward~\cite{xu2023imagereward} and HPS~\cite{wu2023human} for preference-oriented quality, and CLIP score~\cite{hessel2021clipscore,gong2026learning} for prompt-image semantic consistency. We use NFEs as the main inference-cost measure, with additional wall-clock runtime scaling results provided in the supplementary material.

\subsubsection{Baselines.}
For controlled comparison, we evaluate all methods on two diffusion backbones, the official Stable Diffusion v3 (SDv3) and FLUX-1.dev (Flux). We compare MIDS with the Vanilla sampling without test-time scaling and representative diffusion TTS baselines. The TTS baselines cover both initial-noise search methods, including \emph{Best-of-N} and \emph{zeroth-order search}~\cite{ma2025inference}, and trajectory-level search method, including Feynman-Kac (FK) steering~\cite{singhal2025general}. Since the official implementation of \cite{ren2025scale} is not publicly available at the time of submission, we discuss it in related work but do not include it in the quantitative comparison.

\subsubsection{Implementation Details.}
We use the default inference configuration of each backbone, with 50 denoising steps for FLUX and 28 steps for SDv3. Unless otherwise specified, all methods follow the official default setting and use the ODE-based FlowMatch-Euler scheduler~\cite{esser2024scaling} at a resolution of \(512\times512\). We use ImageReward~\cite{xu2023imagereward} as the default reward model for candidate selection. For fair comparison, we align inference-time budgets using NFEs~\cite{Tan_2026_CVPR}, defined as the total number of denoising model evaluations. We use the official prompt sets and evaluation scripts for GenEval and T2I-CompBench. Additional details on ODE/SDE sampling settings, wall-clock runtime analysis, GPU configuration, and random seed settings are provided in the supplementary material.

\subsection{Main Results}

\begin{figure*}[t]
    \centering
    \begin{subfigure}[t]{0.32\textwidth}
        \centering
        \includegraphics[width=\linewidth]{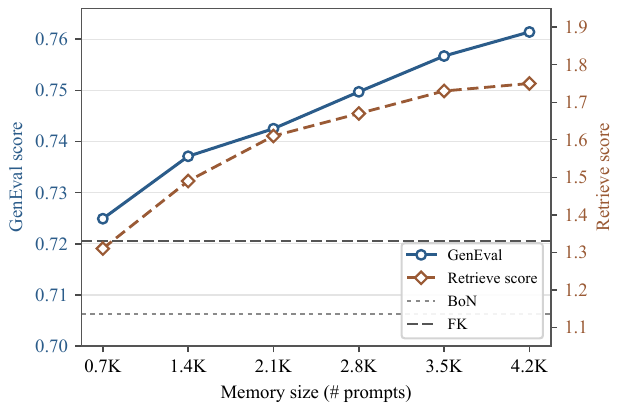}
        \caption{Memory capacity scaling.}
        \label{fig:memory_scaling}
    \end{subfigure}
    \hfill
    \begin{subfigure}[t]{0.32\textwidth}
        \centering
        \includegraphics[width=\linewidth]{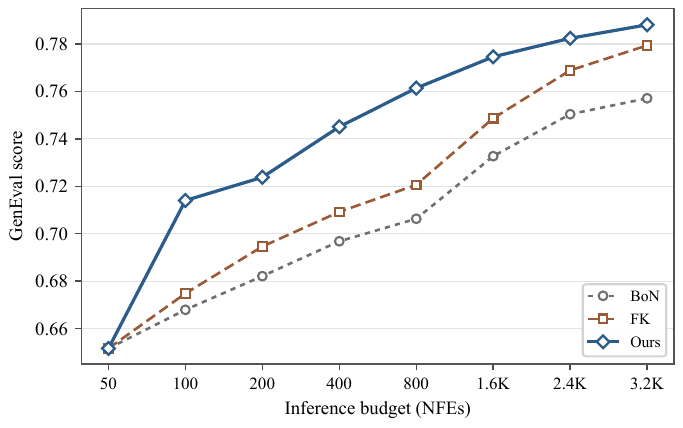}
        \caption{Initial-noise NFE scaling.}
        \label{fig:nfe_scaling}
    \end{subfigure}
    \hfill
    \begin{subfigure}[t]{0.32\textwidth}
        \centering
        \includegraphics[width=\linewidth]{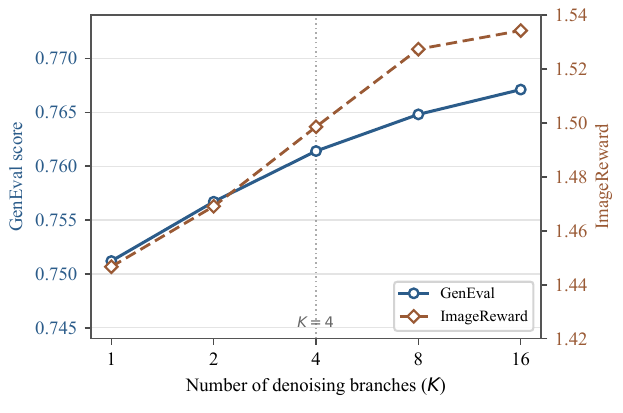}
        \caption{Branch scaling.}
        \label{fig:branch_scaling}
    \end{subfigure}
    \caption{Scaling behavior of MIDS. 
(a) Increasing memory size improves retrieval quality and GenEval performance. 
(b) Increasing initial-noise NFEs shows that MIDS achieves comparable gains to BoN and FK with fewer samples. 
(c) Increasing denoising branches improves GenEval and ImageReward up to \(K=4\), with diminishing returns afterward.}
    \label{fig:scaling_analysis}
\end{figure*}

\subsubsection{Quantitative Evaluation.}
Before evaluation, we construct a fixed noise memory using 4,200 prompts from the T2I-CompBench training split. The memory is built offline and is not updated with test prompts, ground-truth labels, or benchmark feedback during evaluation, avoiding direct test-set leakage. The effect of memory capacity is further analyzed in the scaling analysis section.

With this fixed memory, MIDS consistently improves diffusion TTS across both initialization-level and trajectory-level baselines. As shown in Table~\ref{tab:main_results_merged}, BoN and ZO improve over Vanilla sampling by searching over initial noises, while FK achieves stronger results through trajectory-level search. MIDS further surpasses the strongest GenEval baseline, FK, improving the score from 0.7206 to 0.7638 on FLUX and from 0.7126 to 0.7519 on SDv3, corresponding to relative gains of 6.0\% and 5.5\%. MIDS also achieves the best results across all T2I-CompBench categories on both backbones. Since ImageReward is used as the verifier, the IR score is reported only as a reference preference metric rather than the primary benchmark metric. We further analyze the effect of verifier choice in the supplementary material. These results demonstrate the effectiveness of MIDS across different generators and compositional settings.

\subsubsection{Qualitative Evaluation.}
Figure~\ref{fig3:main} presents qualitative comparisons on GenEval prompts using FLUX. Each row corresponds to one prompt, and the columns show the base model, TTS baselines, MIDS, and the detail-sensitive regions estimated by MIDS during denoising. In these examples, the base model may exhibit object composition and relational grounding errors, such as merging the cow and the stop sign into an unnatural object in the second row. Existing TTS baselines improve visual quality to some extent, but can still produce errors in fine-grained details or spatial relations. In contrast, MIDS produces more faithful object details in the first and fourth rows and better captures relational prompts such as ``left of'' and ``below'' in the second and third rows. The visualized masks concentrate around key objects and relation-bearing structures, indicating that MIDS directs refinement toward regions relevant to fine-grained generation quality. Additional visual comparisons and mask analyses are provided in the supplementary material.

\subsection{Analysis and Discussions}

\subsubsection{Ablation Study.}
We ablate the two key components of MIDS: Retrieval-Augmented Noise Proposal (RANP) and Detail-Sensitive Reward Evaluation (DSRE). Compared with BoN, RANP-only improves GE by 6.4\%, showing that the GMM proposal provides a stronger initialization distribution than Gaussian sampling. DSRE-only improves HPS by 5.0\% and CLIP by 4.6\%, indicating that detail-sensitive reward feedback improves candidate ranking beyond the verifier-aligned metric. Full MIDS achieves the best results, improving GE, HPS, and CLIP by 8.1\%, 15.4\%, and 9.5\% over BoN, respectively. Fine-grained ablations of RANP and DSRE are provided in the supplementary material.



\begin{table}[t]
\centering
\small
\setlength{\tabcolsep}{6.0pt}
\renewcommand{\arraystretch}{1.00}
\begin{tabular}{lccccc}
\toprule
Method & RANP & DSRE & GE$\uparrow$ & HPS$\uparrow$ & CLIP$\uparrow$ \\
\midrule
Vanilla & \ding{55} & \ding{55} & 0.6516 & 0.293 & 0.273 \\
BoN     & \ding{55} & \ding{55} & 0.7063 & 0.298 & 0.285 \\
RANP    & \checkmark & \ding{55} & 0.7512 & 0.308 & 0.295 \\
DSRE    & \ding{55} & \checkmark & 0.7294 & 0.313 & 0.298 \\
MIDS    & \checkmark & \checkmark & \textbf{0.7638} & \textbf{0.344} & \textbf{0.312} \\
\bottomrule
\end{tabular}
\caption{Main ablation on GenEval with FLUX.}
\label{tab:main_ablation}
\vspace{-0.8em}
\end{table}

\subsubsection{Scaling Analysis.}
We analyze the scaling behavior of MIDS along three dimensions: memory capacity, initial-noise budget, and denoising-branch budget. Increasing the memory size steadily improves GenEval performance and retrieval score, indicating that a larger memory provides more informative noise priors. When scaling the initial-noise budget, MIDS shows higher sample efficiency: it reaches comparable GenEval performance to BoN and FK with roughly one-quarter of the NFEs in low- and medium-budget regimes, and about half of the NFEs in high-budget regimes. Increasing the number of DSRE branches improves both GenEval and ImageReward up to the default setting \(K=4\), after which the gains become marginal. Overall, MIDS benefits from multiple scaling dimensions while maintaining better compute efficiency than existing TTS baselines.


\subsubsection{Further Analysis.}
We provide further analyses in the supplementary material to examine MIDS under practical settings. We visualize GMM-sampled noises through t-SNE method to verify whether the retrieval-augmented prior better covers high-reward regions than standard Gaussian sampling, and study DSRE timesteps to identify when reward-guided trajectory evaluation is most reliable. We also test robustness under different ODE/SDE samplers and verifier choices, and report performance under different wall-clock runtime budgets to analyze the trade-off between inference time and generation quality. These analyses provide additional evidence for the effectiveness, robustness, and practical efficiency of MIDS.


\vspace{-0.8em}
\section{Conclusion}
We presented Memory-Induced Scaling with Detail-Sensitive Feedback (MIDS), a diffusion TTS framework that improves inference-time search through a retrieval-augmented GMM proposal and detail-sensitive reward evaluation. By reusing historical high-reward noises and scoring denoising branches with attention to unstable, structure-rich regions, MIDS improves candidate initialization and reward-guided evaluation. Experiments on GenEval and T2I-CompBench across different backbones show consistent gains in generation quality, compositional fidelity, and inference efficiency over strong TTS baselines. Consequently, MIDS provides a new perspective for diffusion TTS by organizing prompt-conditioned sampling distributions and detail-sensitive reward feedback during inference. More broadly, MIDS provides a training-free optimization strategy to improve diffusion generation in resource-limited or online settings, where model retraining or expensive adaptation is often impractical.

\section*{Acknowledgments}
This work was supported by the National Natural Science Foundation of China (NSFC) under Grants 62632003, U26B20302, and 62576139.

\bibliography{aaai2027}


\end{document}